\pdfoutput=1
\documentclass[11pt]{article}

\usepackage[final]{acl}

\usepackage{times}
\usepackage{latexsym}

\usepackage[T5,T1]{fontenc}
\newcommand{\vi}[1]{{\fontencoding{T5}\selectfont #1}}
\usepackage[utf8]{inputenc}
\usepackage{newunicodechar}
\newunicodechar{↔}{\leftrightarrow}
\usepackage{microtype}

\usepackage{inconsolata}

\usepackage{graphicx}
\usepackage{amsmath}
\usepackage{amssymb}
\usepackage{algorithm}
\usepackage{algpseudocode}
\usepackage{pifont}  % for \ding{51} (checkmark) and \ding{55} (cross)
\usepackage{booktabs}
\usepackage{multirow}

\title{Adaptive Synchronous Text Stream Refinement via Monotonic~Latency-Aware Training}

\author{
  \textbf{Khanh Le\textsuperscript{1,2,}\thanks{Equal contribution.}},
  \textbf{Kiet Anh Hoang\textsuperscript{2,}\footnotemark[1]},
  \textbf{Bao Nguyen\textsuperscript{2}},
  \textbf{Duy Vo\textsuperscript{2}},
  \textbf{Dung Vo\textsuperscript{2}},
  \textbf{Thai Tran\textsuperscript{2}},
  \\
  \textbf{Edward Nguyen\textsuperscript{2}},
  \textbf{Danh Vo\textsuperscript{2}},
  \textbf{Vu Le\textsuperscript{2}},
  \textbf{Mai Nguyen\textsuperscript{2}},
  \textbf{Khoa D. Doan\textsuperscript{1}}
  \\
  \\
  \textsuperscript{1}VinUniversity, Vietnam\quad
  \textsuperscript{2}UNEY, Switzerland
  \\
  {\fontfamily{cmtt}\selectfont \{khanhld218, khoadoan106\}@gmail.com, kiet.ha@uney.com}
}

\begin{document}
\maketitle
\begin{abstract}

Incremental text streams from real-time applications such as streaming automatic speech recognition (ASR), translation, and live writing assistants frequently suffer from compounding corruptions, including formatting omissions, casing errors, and diverse typographical or acoustic noise. Prior streaming post-processing methods remain fragmented, relying on rule-based tagger-transducer cascades that scale poorly and cannot execute complex, multi-word structural rewrites. Meanwhile, simultaneous sequence generation models are optimized for cross-lingual reordering. When applied to monotonic intra-lingual refinement, their fixed positional schedules (e.g., wait-$k$) suffer from tokenization asymmetry, resulting in severe decoder misalignment and hallucinations. In this work, we present an end-to-end seq2seq framework for synchronous text stream refinement, introducing (1) adaptive phrase-aligned mixup training with stochastic cross-attention masking to mitigate misalignment hallucinations; (2) a forced latency penalty loss regularizing the decoder toward monotonic alignment; and (3) a dynamic emission policy leveraging weak cross-attention to newly arrived frontier tokens. Evaluated on Vietnamese, our model narrows the gap to offline quality while dominating all simultaneous generation baselines across all latency budgets, achieving $1.58\times$ inference throughput via fully cached, batched execution. Additional experiments with an alternative backbone and an English benchmark confirm this robust quality-latency behavior, while evaluation on real ASR transcripts yields a 12.1\% relative reduction in word error rate. Our code is available at \url{https://github.com/khanld/text-stream-refinement}.

\end{abstract}

\section{Introduction}
\label{sec:introduction}

Real-time speech and language processing applications, such as streaming automatic speech recognition (ASR)~\citep{le24_interspeech}, simultaneous translation~\citep{ma2019stacl}, and live captioning~\citep{yamamoto2021see}, generate incremental text streams that must be processed token by token. These raw streams exhibit compounding corruptions: missing punctuation and capitalization~\citep{nguyen20d_interspeech}, unnormalized semiotic entities and out-of-vocabulary phrases~\citep{nguyen2023adapitn}, ASR-induced insertions, subword misspellings, and word merges~\citep{le2025segaug}, and typographical noise from interactive typing, including transpositions, character deletions, and dropped diacritics~\citep{gan2024reasoning}. In languages such as Vietnamese, regional pronunciation variations further introduce consonant confusion patterns (e.g., \texttt{d}$\leftrightarrow$\texttt{gi}, \texttt{s}$\leftrightarrow$\texttt{x}) that manifest across both ASR transcriptions and informal typed text~\citep{do2021vsec}. We define the incremental conversion of these noisy sequences into formatted written text as \emph{synchronous text stream refinement}.

Prior work addresses these errors largely in isolation and offline. Task-specific models for inverse text normalization (ITN)~\citep{sproat17_interspeech, sunkara2021neural, nguyen2023adapitn}, formatting restoration~\citep{nguyen20d_interspeech}, spelling correction~\citep{do2021vsec}, and LLM-based correction~\citep{tang2026chain} require complete utterances. Conversely, streaming systems~\citep{gaur2023streaming, ho25_interspeech} utilize hybrid tagger-transducer pipelines over text chunks. However, their reliance on rule-based Weighted Finite-State Transducers (WFSTs) limits scalability, complex multi-word structural rewrites, and robust error recovery~\citep{le2025segaug, hoang26_interspeech}.

A natural alternative is to adapt end-to-end simultaneous machine translation (SiMT) models to this task. However, SiMT, which enables incremental generation~\citep{ma2019stacl, zhang2023hidden, wang2025conversational}, optimizes for cross-lingual reordering by prioritizing \emph{strong} anticipatory attention to future tokens. Synchronous refinement is fundamentally different: it is monotonic yet exhibits structural asymmetry, where a single target token often corresponds to a multi-word source phrase. Consequently, fixed-offset policies, such as wait-$k$, systematically misalign the decoder, causing hallucinations and training-inference mismatch~\citep{raffel2023shiftable, hoang26_interspeech}. While \citet{hoang26_interspeech} recently proposed a streaming end-to-end ITN model using a Read-Tag-Write policy, achieving performance comparable to offline models and outperforming hybrid and wait-$k$ baselines, their approach focuses narrowly on ITN rather than comprehensive, synchronous text stream refinement.

To overcome these challenges, we propose an end-to-end framework tailored for synchronous text stream refinement. First, we replace fragmented pipelines by unifying the resolution of diverse corruptions into a single comprehensive model. Second, to resolve the misalignments and hallucinations of fixed schedules like wait-$k$, we dynamically synchronize generation with the incoming stream. During training, we ground the decoder in phrase-level alignments and apply a latency penalty to ensure sufficient source evidence and enforce monotonicity. During inference, we exploit the inherent monotonicity of intra-lingual refinement: rather than anticipating future context, the model commits to a prediction once cross-attention to the newest frontier token decays. 
Our main contributions are as follows:

\begin{itemize}
    \item \textbf{Monotonic Latency-Aware Training:} We introduce \emph{Adaptive Phrase-Aligned Mixup Training} and a \emph{Forced Latency Penalty Loss}. Combining stochastic phrase-aligned masking with a future-attention penalty ensures target tokens observe sufficient source evidence. This removes the positional misalignment of wait-$k$, reduces the training-inference gap, and biases the decoder toward monotonic alignment.
    \item \textbf{Dynamic Weak-Attention Emission Policy:} We propose an adaptive, zero-overhead inference mechanism. Since monotonic refinement requires no future context anticipation, the decoder emits tokens once attention to the newest source token weakens, indicating that the prediction is grounded in the observed prefix, without requiring an external policy network.
    \item \textbf{Comprehensive Evaluation:} We evaluate our framework on Vietnamese, an isolating, tonal language where regional variations, ASR corruptions, and minor mistypes drastically alter downstream meaning~\citep{nguyen2019deep, nguyen2023adapitn, do2021vsec}. Built on T5~\citep{raffel2020exploring}, our model closely approaches non-streaming offline quality while operating at substantially lower latency than simultaneous generation baselines. We additionally compare against a hybrid tagger-WFST pipeline, validate the framework with a second backbone (BARTpho) and on an English text normalization benchmark, and evaluate on real ASR transcripts, observing a consistent quality-latency trade-off.
\end{itemize}

% \textbf{Model checkpoint and implementation details will be publicly available} to support reproducibility and facilitate future research.

\section{Related Work}
\label{sec:related_work}
\paragraph{Error Profiles.}
Real-time text streams exhibit compounding corruptions: structural formatting loss, ASR artifacts~\citep{le2025segaug}, and interactive keyboard noise~\citep{gan2024reasoning}. Prior solutions address them separately: ITN models normalize semiotic and phonetic spans~\citep{sunkara2021neural, nguyen2023adapitn}, capitalization and punctuation models restore boundaries and casing~\citep{nguyen20d_interspeech}, and spelling correction models resolve mistypes and regional misspellings~\citep{do2021vsec}. We instead train a single model to resolve all these error types jointly. Details of the complete error taxonomy are provided in Appendix~\ref{app:data_analysis}.

\paragraph{Offline and Streaming Text Refinement.}
ITN and formatting traditionally rely on rule-based WFST grammars, such as Kestrel~\citep{ebden2015kestrel} and NeMo~\citep{zhang21ja_interspeech}, offline seq2seq models~\citep{sunkara2021neural}, or sequence taggers~\citep{antonova22_interspeech, nguyen2023adapitn}. Although recent LLM-based generative frameworks perform unified correction~\citep{tang2026chain}, they require complete utterances. Streaming systems typically process chunks via hybrid tagger-transducer pipelines~\citep{gaur2023streaming, ho25_interspeech}, yet rigid tag-and-WFST cascades cannot perform flexible, context-dependent multi-word rewrites or recover from severe ASR boundary errors~\citep{do2021vsec, le2025segaug}, while manual rule authoring limits scalability. While \citet{hoang26_interspeech} introduced a streaming end-to-end ITN model with a Read-Tag-Write policy to remove manual rules, it still relies on a separate span tagger. In contrast, our framework uses a single data-driven seq2seq model at inference without external taggers, transducers, or fixed-offset policies.

\paragraph{Streaming Transducers.}
Neural transducers~\citep{graves2012sequence} are a standard architecture for streaming ASR and could in principle be applied to text-to-text refinement. They are, however, locally normalized, which \citet{variani2022global} identify as a source of label bias that limits a streaming model's ability to revise early decisions, whereas formatting decisions often depend on upcoming context. For low-resource languages such as Vietnamese, existing open-source ASR models and datasets are predominantly spoken-form and lack written-text formatting~\citep{le2025chunkformer, vu-etal-2026-vietnamese}, leaving normalization and punctuation to a downstream stage. We therefore study refinement as a separate text-to-text stage, which also covers typed input, and adopt an encoder-decoder architecture whose cross-attention offers an explicit signal for emission control. We do not compare against a text-to-text transducer experimentally.

\paragraph{Simultaneous Sequence Generation.}
Incremental generation is extensively studied in SiMT, where models alternate between reading source tokens and writing targets. Fixed schedules, such as static wait-$k$~\citep{ma2019stacl} or Multipath Wait-$k$~\citep{elbayad20_interspeech}, impose constant positional lags, while MoE Wait-$k$~\citep{zhang-feng-2021-universal} adds elasticity by routing inputs across specialized experts. Conversely, adaptive policies dynamically determine read/write boundaries using trainable monotonic pointers~\citep{arivazhagan2019monotonic}, cross-attention alignment heuristics (\emph{AlignAtt},~\citealt{papi23_interspeech}), or information-theoretic prefix balances (\emph{ITST},~\citealt{zhang-feng-2022-information}; \emph{Wait-info},~\citealt{wait-info}). Because SiMT targets cross-lingual translation, these methods are designed to handle long-range anticipatory dependencies and structural reordering. By contrast, intralingual refinement is monotonic, rendering fixed token offsets prone to tokenization-induced misalignment and trainable controllers unnecessarily costly. Our policy is closest to AlignAtt in inspecting cross-attention and to ITST and Wait-info in shaping the policy signal during training: rather than applying a post-hoc alignment heuristic to an unregularized model, we emit once the cross-attention mass on the newest frontier tokens drops below a threshold, providing a backward-grounded signal that the prediction is anchored in the observed prefix. Training the decoder with phrase-aligned masks and a forced latency penalty makes this signal reliable without introducing extra parameters.

\section{Methodology}
\label{sec:methodology}

\begin{figure*}[t]
    \centering
    \includegraphics[width=\textwidth]{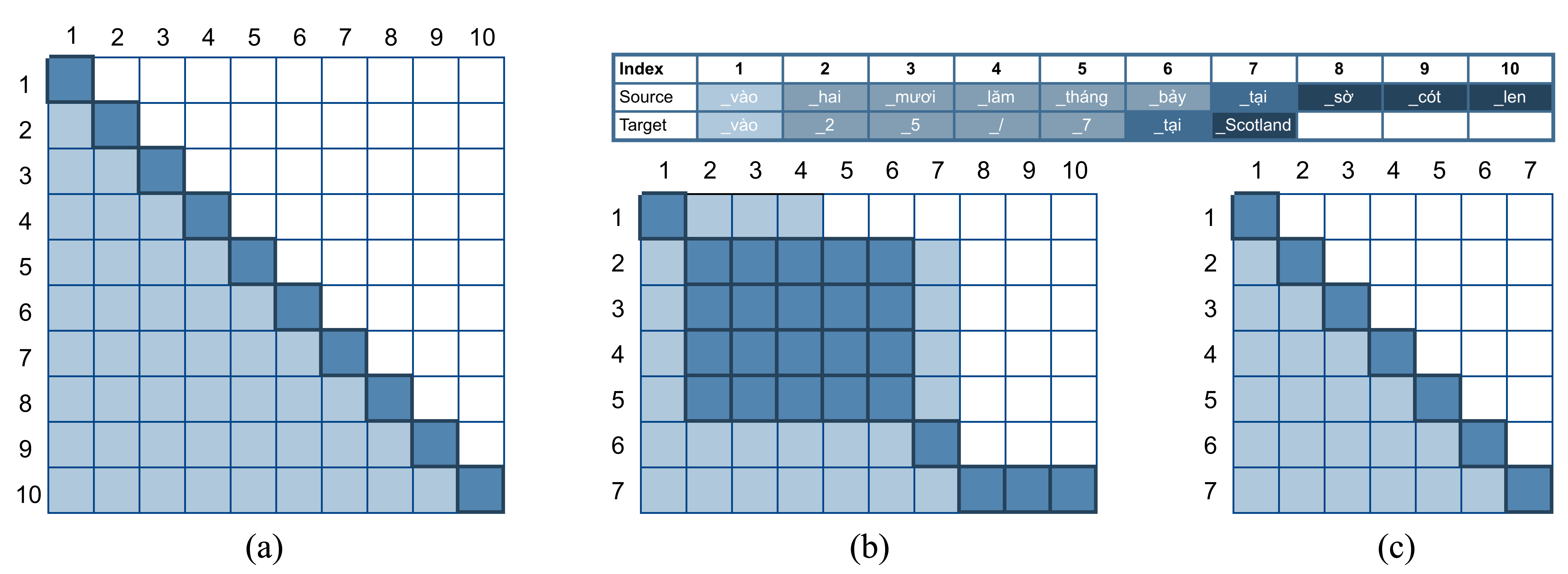}
    \caption{(a) Encoder self-attention mask. (b) Decoder cross-attention mask. (c) Decoder self-attention mask. Colored cells indicate visible attention positions, while blank cells are masked. Dark blue denotes exact phrase alignment, and light blue on the right indicates the lookahead region. The table illustrates phrase alignment, where the same color indicates exact alignment between source and target phrases.}
    \label{fig:method_overview}
\end{figure*}

We formulate synchronous text stream refinement as a simultaneous seq2seq task: given a noisy source stream $\mathbf{x} = (x_1, \dots, x_S)$, the model incrementally generates a refined target stream $\mathbf{y} = (y_1, \dots, y_T)$, jointly deciding \emph{what} to generate and \emph{when} to emit. Because refinement exhibits tokenization asymmetry, where a single target token may map to a multi-word source phrase, fixed-schedule policies systematically misalign the decoder and induce hallucinations. To synchronize generation and enforce strict monotonicity, we build on T5~\citep{raffel2020exploring} and introduce three components: (1) adaptive phrase-aligned mixup training (with attention masking strategies illustrated in Figure~\ref{fig:method_overview}), (2) a forced latency penalty loss, and (3) a dynamic weak-attention emission policy.

\subsection{Adaptive Phrase-Aligned Mixup Training}
\label{subsec:mixup_training}

\paragraph{Failure of wait-$k$ for text refinement.}
The standard wait-$k$ policy~\citep{ma2019stacl} assumes a roughly one-to-one token ratio between source and target. In text refinement, however, this assumption breaks down severely: a single target token (e.g., a normalized numeral ``5,413'') may correspond to a multi-word source phrase (e.g., \vi{``năm nghìn bốn trăm mười ba''}), while many source tokens (e.g., plain words) map one-to-one to their targets. A fixed positional offset $k$ therefore systematically misaligns the decoder: it either forces the model to predict a target token before the corresponding source phrase has been read, causing hallucinations, or it introduces unnecessary latency for simple copy operations. This misalignment occurs in both training and inference, making wait-$k$ unreliable for refinement tasks.

\paragraph{Phrase-level alignment as the foundation.}
Our approach instead exploits the deterministic phrase-level source-target alignments produced during dataset construction. Each source phrase is tokenized into a contiguous span of subword tokens. The end position of that span, $e(p)$, is the index of the last source token belonging to phrase $p$. For each target token $y_i$ belonging to target phrase $q$, we identify the corresponding source phrase $p(q)$ and set the alignment boundary (as demonstrated by the color-coded alignment in Figure~\ref{fig:method_overview}):
\begin{equation}
\label{eq:align_boundary}
    a(i) = e(p(q))
\end{equation}
This gives the exact index of the last source token that is semantically necessary for predicting $y_i$, regardless of tokenization asymmetry.

\paragraph{Stochastic lookahead masking.}
Inspired by multipath wait-$k$ training~\citep{elbayad20_interspeech} and dynamic right-context masking for streaming ASR~\citep{le24_interspeech}, we introduce a stochastic lookahead margin $m$ sampled per token from a configurable set $\mathcal{M}$. The cross-attention mask $M \in \{0,1\}^{T \times S}$ (depicted in Figure~\ref{fig:method_overview}b) is then:
\begin{equation}
    M_{i,j} = \mathbf{1}\bigl[j \le a(i) + m_i\bigr]
\end{equation}
where $m_i \sim \text{Uniform}(\mathcal{M})$ and $M_{i,j}=1$ permits target token $y_i$ to attend to source token $x_j$. At $m_i = 0$, the target token sees exactly its corresponding source phrase, while a positive $m_i$ adds extra right-context tokens beyond the phrase end. The EOS target token is always permitted to attend to all source tokens.

Mask application is itself stochastic at the batch level, where each batch is masked with probability $\rho \in (0,1]$. This mixup between streaming and non-streaming acts as a curriculum, allowing a single model to simultaneously learn high-quality offline refinement and low-latency streaming generation. Because the mask is grounded in phrase-level alignments rather than positional offsets, the decoder is never forced to predict a target token before its source evidence is available, avoiding the misalignment-induced hallucinations of wait-$k$ while retaining its latency-control benefits.

\subsection{Efficient Batched Inference with Encoder and Decoder Caching}
\label{subsec:caching}

The self-attention KV-cache mechanism is widely used, particularly in causal inference. However, caching in encoder-decoder architectures is more challenging due to the presence of the cross-attention module. When new source tokens arrive, the decoder's cross-attention must recompute attention over the newly appended source inputs. Consequently, the decoder self-attention states also need to be recomputed, preventing effective reuse of cached representations. Furthermore, this inference behavior still does not align with training, even if the encoder is causal, since target tokens are trained to attend to the full source sequence. In contrast, Adaptive Phrase-Aligned Mixup enables partial cross-attention between the decoder and encoder, making KV-caching feasible during streaming inference.

We employ KV caching on both the encoder and decoder sides. The causal encoder processes only the new token $x_s$ at each step and reuses cached keys and values, reducing the per-step encoder cost from $\mathcal{O}(s^2)$ to $\mathcal{O}(s)$. The decoder forwards only the last committed token $y_{i-1}$ with cached self- and cross-attention states, reducing the per-step cost from $\mathcal{O}(i^2 + i \cdot s)$ to $\mathcal{O}(i + s)$. Because the encoder is causal, the hidden state of a past source position is never revised, so its cross-attention keys and values are permanent and only the newly revealed $\mathbf{h}_s$ is projected and appended at each step. For batched inference, cache slots beyond each sequence's true length are masked out. The full formulation and details are given in Appendix~\ref{subsec:padding_masks}.

\subsection{Forced Latency Penalty Loss}
\label{subsec:latency_loss}
A key limitation of phrase-aligned training is the training-inference mismatch in attention behavior. During training, exact phrase alignments are available, allowing target tokens to attend only to aligned source tokens and avoid distributing attention to unrelated inputs. During inference, however, alignments are unavailable, and the model's attention may spread to newly arrived but irrelevant source tokens. The Adaptive Phrase-Aligned Mixup itself does not explicitly regulate attention to unrelated tokens. Thus, despite the adaptive masking strategy constraining the decoder's receptive field, seq2seq models still tend to place attention near the boundary of the visible context and delay generation until the latest available source tokens are observed.

To address this, we introduce a \emph{Forced Latency Penalty Loss} as an auxiliary regularization term applied to \emph{every} decoder layer rather than to a single chosen layer, so that the inductive bias toward monotonic alignment is injected uniformly through the decoder stack. Let $W^{(l)} \in [0,1]^{H \times T \times S}$ denote the cross-attention tensor of decoder layer $l \in \{1, \dots, L_{\text{dec}}\}$, where $H$ is the number of attention heads. We average across heads at each layer to obtain a per-layer attention matrix:
\begin{equation}
    \bar{W}^{(l)} \;=\; \frac{1}{H} \sum_{h=1}^{H} W^{(l)}_{h}
\end{equation}
where $\bar{W}^{(l)}_{i,j}$ is the resulting attention probability of target token $y_i$ to source token $x_j$ at decoder layer $l$. The set of misaligned positions is defined by the cross-attention mask:
\begin{equation}
    \mathcal{S}_{\text{mis}} \;=\; \{(i,j) \mid M_{i,j} = 0\}
\end{equation}
The penalty loss averages uniformly over all layers and forbidden positions:
\begin{equation}
    \mathcal{L}_{\text{pen}}
        = -\frac{1}{L_{\text{dec}}\,\lvert\mathcal{S}_{\text{mis}}\rvert}
            \sum_{l=1}^{L_{\text{dec}}} \sum_{(i,j)\in\mathcal{S}_{\text{mis}}}
            \log\!\bigl(1 - \bar{W}^{(l)}_{i,j} + \epsilon\bigr)
\end{equation}
where $\epsilon$ is a small constant for numerical stability. The total training objective combines the standard cross-entropy loss $\mathcal{L}_{\text{ce}}$ with the latency penalty:
\begin{equation}
    \mathcal{L}_{\text{total}} = \mathcal{L}_{\text{ce}} + \lambda\,\mathcal{L}_{\text{pen}}
\end{equation}
where $\lambda$ controls the penalty strength. By discouraging attention from spreading to irrelevant future tokens, $\mathcal{L}_{\text{pen}}$ trains the model to commit earlier and more confidently, directly improving quality at aggressive latency budgets.

\subsection{Dynamic Weak-Attention Emission Policy for Simultaneous Inference}
\label{subsec:emission_policy}
During inference, the source stream $\mathbf{x}$ arrives token by token. At each encoder step $s$, the model has observed $\mathbf{x}_{\le s}$, and the decoder decides whether to emit the next target token or wait for additional source context. In SiMT, adaptive policies detect \emph{strong} attention to future tokens as the signal to keep reading, because cross-lingual reordering creates genuine long-range dependencies. Synchronous text refinement is fundamentally different: the transformation is monotonic and left-to-right, so the reliable signal is \emph{weak} attention to the newest source token, indicating that sufficient evidence has already been accumulated from the observed prefix. This criterion matches the attention behavior encouraged by our training objectives.

\paragraph{Emission criterion.}
Let $l \in \{1, \dots, L_{\text{dec}}\}$ denote a chosen probe layer of the decoder, and let $W^{(l)} \in [0,1]^{H \times s}$ denote the cross-attention weights of the current target token $y_i$ over $\mathbf{x}_{\le s}$ at layer $l$, where $H$ is the number of attention heads. We define the head-averaged attention vector
\begin{equation}
    \label{eq:emit_w_def}
    \mathbf{w}^{(s)} \;=\; \frac{1}{H}\sum_{h=1}^{H} W^{(l)}_{h,:} \;\in\; \mathbb{R}^{s}
\end{equation}
so that $w^{(s)}_j$ is the average attention placed by $y_i$ on source token $x_j$. We emit $y_i$ as soon as the attention weight on the most recently arrived token $x_s$ falls below a floor threshold $\tau_{\text{emit}}$:
\begin{equation}
    w^{(s)}_s \;<\; \tau_{\text{emit}}
\end{equation}
Intuitively, a small $w^{(s)}_s$ signals that the decoder is no longer anticipating information from the current frontier. It has already grounded its prediction in tokens further left in the observed prefix and can safely commit. At the final encoder step ($s = S$), any remaining tokens are emitted greedily until EOS.

\paragraph{Inference loop.}
Algorithm~\ref{alg:emission} summarizes the streaming inference procedure. This policy requires no separate policy network and no alignment supervision at inference time. 
\begin{algorithm}[!ht]
\small
\caption{Emission Policy.}
\label{alg:emission}
\begin{algorithmic}[1]
\Require source $x_1,\dots,x_S$; threshold $\tau_{\text{emit}}$; probe layer $l$
\State $\hat{\mathbf{y}} \leftarrow [\texttt{<pad>}]$
\For{$s = 1,\dots,S$}
    \State encode $x_s$ and refresh cross-attention KV
    \While{\textbf{true}}
        \State $(y_{\text{next}},\, \mathbf{w}^{(s)}) \leftarrow \text{Dec}(\hat{\mathbf{y}}_{-1})$ \Comment{x-attn at $l$}
        \If{$y_{\text{next}} = \texttt{<eos>}$}\; \textbf{return} $\hat{\mathbf{y}}$ \EndIf
        \If{$w^{(s)}_s < \tau_{\text{emit}}$ \textbf{or} $s = S$}
            \State $\hat{\mathbf{y}} \leftarrow [\hat{\mathbf{y}};\, y_{\text{next}}]$ \Comment{commit}
        \Else
            \State \textbf{break} \Comment{wait for next source token}
        \EndIf
    \EndWhile
\EndFor
\end{algorithmic}
\end{algorithm}

\section{Experiments}
\label{sec:experiments}

\subsection{Dataset}
\label{subsec:dataset}

We build our corpus from the binhvq2 news corpus~\citep{binhvq2-corpus} ($\sim$6B words), generating 5M/50K/50K train/dev/test pairs. Each pair maps a noisy source to its refined target, covering punctuation, capitalization, semiotic normalization (numbers, dates, currencies, fractions, addresses), OOV phonetic expressions, grammar errors, and orthographic corruptions.
The clean pairs are generated deterministically: written news sentences serve as targets, and hand-written, rule-based normalization grammars in the style of production systems~\citep{ebden2015kestrel} map each written phrase to its spoken form, while punctuation and casing are removed. The pipeline therefore records \textbf{phrase-level source-target alignments} by construction rather than predicting them: each source phrase (e.g., a spoken number expression) is stored together with its target phrase (e.g., the written numeral). This correspondence forms the basis of our Adaptive Phrase-Aligned Mixup Training (Section~\ref{subsec:mixup_training}). Further details are given in Appendix~\ref{subsec:dataset_details}.

The remaining corruptions are synthetic. We apply stochastic online augmentation to the source text using three operators: \textbf{(1) character-level corruptions}, involving random per-character deletions, duplications, and diacritic removal (e.g., \vi{ố} $\rightarrow$ \vi{ó}, \vi{ề} $\rightarrow$ \vi{e}); \textbf{(2) word-level perturbations}, merging adjacent tokens (e.g., \vi{\texttt{``đô la''}} $\rightarrow$ \vi{\texttt{``đôla''}}) together with dictionary-based whole-word substitutions from a curated correction-pair list; and \textbf{(3) grammar-aware substitutions} from a curated Vietnamese confusion-pair dictionary, applied in a position-aware manner to mimic common spelling confusions (e.g., \texttt{d}$\leftrightarrow$\texttt{gi}, \texttt{s}$\leftrightarrow$\texttt{x}). 
These augmentations simulate ASR misspellings~\citep{le2025segaug}, typing errors~\citep{gan2024reasoning}, and other common grammatical errors in Vietnamese.

\subsection{Experimental Setup}
\label{subsec:setup}

\paragraph{Model.}
We fine-tune \texttt{VietAI/envit5-base}\footnotemark, a 275M-parameter T5-base model pretrained on Vietnamese text, as the backbone. Model configuration details are provided in Appendix~\ref{subsec:training_config} (Table~\ref{tab:training_config}).
\footnotetext{\url{https://huggingface.co/VietAI/envit5-base}}

\paragraph{Training.}
We train in two phases: (1) \textbf{Phase~1 (Hyperparameter Search):} we tune the per-batch masking probability $\rho$ and the forced latency penalty weight $\lambda$ on a randomly sampled subset of 500K training pairs, with all remaining settings fixed; and (2) \textbf{Phase~2 (Final Training):} we fix the best configuration from Phase~1 ($\rho = 0.3$ and $\lambda = 0.5$) and train on the full 5M-pair corpus. Both phases share the same recipe: 20 epochs, per-device batch size 96, gradient accumulation 4, on $4\times$ NVIDIA H200 NVL GPUs with mixed precision. We use the AdamW optimizer with a peak learning rate of $1\times10^{-4}$, a linear warm-up over the first $5\%$ of training steps followed by cosine decay, and gradient clipping at a max norm of $5.0$. The stochastic lookahead margin set is $\mathcal{M} = \{0, 1, 2, 3, 4, 5\}$.

\begin{figure*}[t]
    \centering
    \includegraphics[width=0.9\textwidth]{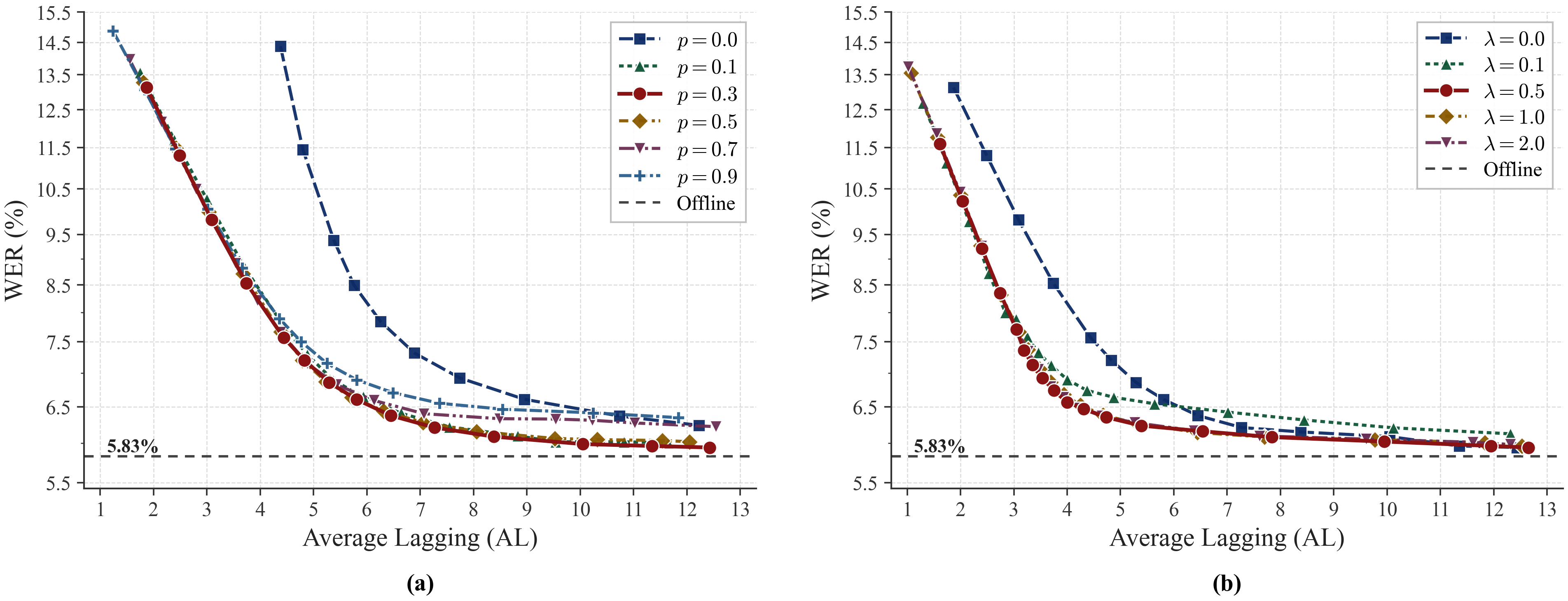}
    \caption{WER versus Average Lagging under different hyperparameter settings: (a) varying cross-attention mask probabilities $\rho$, and (b) varying penalty weights $\lambda$, with $\rho$ fixed to the optimal value ($0.3$) from the left panel.}
    \label{fig:ablation_rho}
    \label{fig:ablation_lambda}
\end{figure*}

\paragraph{Evaluation.}
During inference, our model employs greedy decoding with the emission policy in Section~\ref{subsec:emission_policy} using the best probe layer $l = 12$. Following prior work~\citep{sunkara2021neural}, we evaluate refinement quality using \textbf{WER} and \textbf{I-WER}, where \textbf{WER} measures the overall transcription error rate and \textbf{I-WER} specifically quantifies errors related to text refinement quality. Latency is measured using \textbf{Average Lagging (AL)}~\citep{ma2019stacl}, which quantifies the token-level delay behind the incoming source stream.

\paragraph{Baselines.}
We compare our method against six baselines: (1) \textbf{Offline T5}, (2) \textbf{Multipath Wait-$k$}, (3) \textbf{AlignAtt}, (4) \textbf{ITST}, (5) \textbf{Wait-info}, and (6) \textbf{MoE Wait-$k$}. Implementation details are provided in Appendix~\ref{subsec:baseline_impl}.

\section{Results}
\label{sec:results}

\subsection{Phase 1: Hyperparameter Search}
\label{subsec:quality_latency}

\paragraph{Effect of the mixup probability $\rho$.} Figure~\ref{fig:ablation_rho}a shows the effect of varying the per-batch masking probability $\rho$ used in adaptive phrase-aligned mixup training (Section~\ref{subsec:mixup_training}). When $\rho = 0$, corresponding to a streaming encoder without decoder streaming-constrained batches, the model effectively behaves as an offline T5 under a streaming policy. It performs competitively at high AL but degrades rapidly under tighter latency constraints, as it is never trained to generate outputs before observing a sufficiently large source context. Increasing $\rho$ consistently improves the WER-AL trade-off by exposing the model to stronger streaming supervision. However, excessively large values overemphasize streaming constraints and reduce accuracy in high-AL settings. We find that $\rho = 0.3$ provides the best balance, achieving strong performance across the entire operating range.

\paragraph{Effect of the latency penalty weight $\lambda$.} Figure~\ref{fig:ablation_lambda}b sweeps the Forced Latency Penalty weight $\lambda$ (Section~\ref{subsec:latency_loss}) on top of the best mixup configuration ($\rho = 0.3$). When $\lambda = 0$, the model relies solely on adaptive phrase-aligned supervision and tends to delay generation, resulting in weaker performance under tight latency constraints. Introducing a latency penalty consistently improves the WER-AL trade-off by encouraging earlier emission decisions. We select $\lambda = 0.5$, which achieves the best balance by shifting the curve toward lower latency while preserving accuracy at higher AL. In contrast, excessively large values overemphasize early generation, leading to marginal gains at low latency and slight degradation in high-AL settings.

\subsection{Phase 2: Final Training}
\label{subsec:final_training}

\paragraph{Comparison against streaming baselines.}

\begin{figure*}[t]
    \centering
    \includegraphics[width=\textwidth]{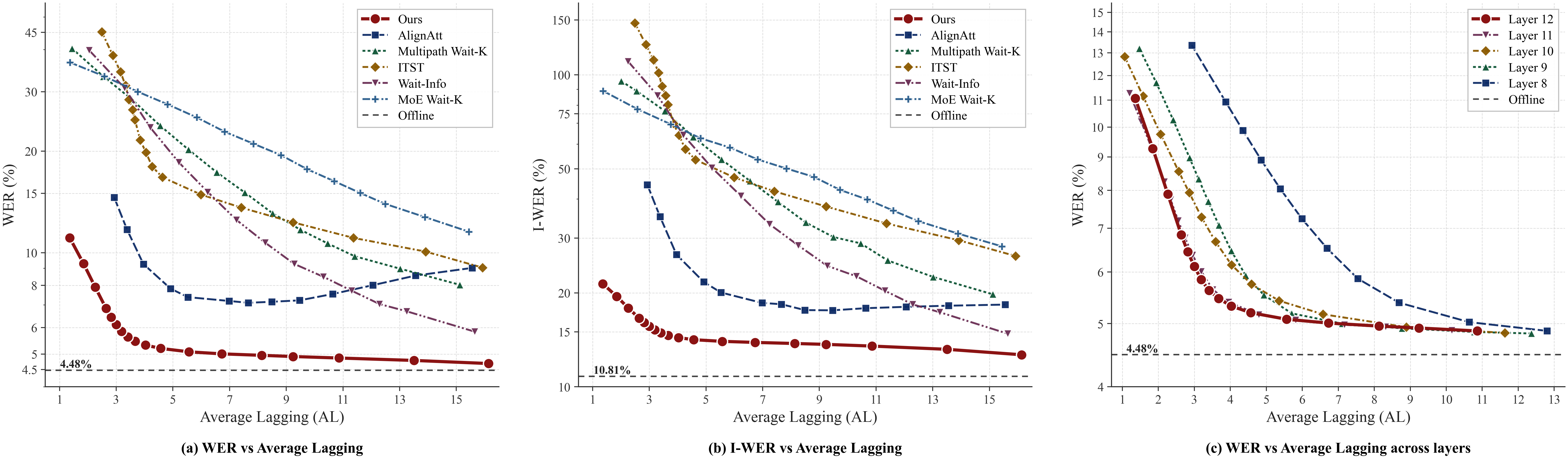}
    \caption{WER (a) and I-WER (b) versus Average Lagging across streaming methods on the full benchmark, with (c) showing performance across different decoder probe layers $l$.}
    \label{fig:full_wer_vs_al}
    \label{fig:full_iwer_vs_al}
    \label{fig:ablation_layer}
\end{figure*}

Figures~\ref{fig:full_wer_vs_al}a and \ref{fig:full_wer_vs_al}b indicate that our policy outperforms every baseline across all settings: at any given AL, it attains the lowest WER, and it is the only method whose curve approaches the offline reference at moderate-to-high AL. Crucially, the gap widens in the low-AL regime that matters most for real-time deployment. Wait-$k$-family approaches degrade sharply in the low-AL regime, since their fixed waiting policy cannot adapt to varying source-target alignments, whereas our dynamic emission policy remains close to the offline upper bound until the latency budget is pushed to the most aggressive end of the range. Full results and detailed analysis are provided in Appendix~\ref{subsec:detailed_results} (Table~\ref{tab:wer_vs_al_full}), alongside a fine-grained $\tau_{\text{emit}}$ sweep and deployment guide in Appendix~\ref{subsec:tau_emit_analysis} (Table~\ref{tab:tau_emit_sweep}).

The same trend is observed when using I-WER, which evaluates only tokens requiring refinement and therefore isolates normalization quality from simple copying behavior. As shown in Figure~\ref{fig:full_iwer_vs_al}b, our method achieves an even larger advantage over all baselines. This improvement is particularly pronounced at low AL, where positional wait-$k$ policies often emit outputs before sufficient source context is available, leading to errors on incomplete phrases and semiotic expressions. Since I-WER heavily penalizes such mistakes, the results indicate that our gains come primarily from improved handling of challenging transformations rather than from the easier copy portions of the input.

\paragraph{Probe layer $l$ analysis.}
The cross-attention probe layer $l$ (Section~\ref{subsec:emission_policy}) is a hyperparameter of our inference policy. Figure~\ref{fig:ablation_layer}c varies $l \in \{8, \dots, 12\}$ across the upper decoder layers ($L_{\text{dec}} = 12$). Performance improves monotonically with layer depth: Layers~8--10 exhibit progressively higher WER in the low-latency regime ($\text{AL} < 5$), whereas the top two layers ($l \in \{11, 12\}$) achieve virtually identical Pareto frontiers with a slight edge for Layer~12 at aggressive latency budgets. We therefore set $l = 12$ (the final decoder layer) for all primary results, noting that either of the top two layers yields optimal performance.

\subsection{Inference Efficiency}
\label{subsec:throughput}
\begin{figure}[t]
    \centering
    \includegraphics[width=\columnwidth]{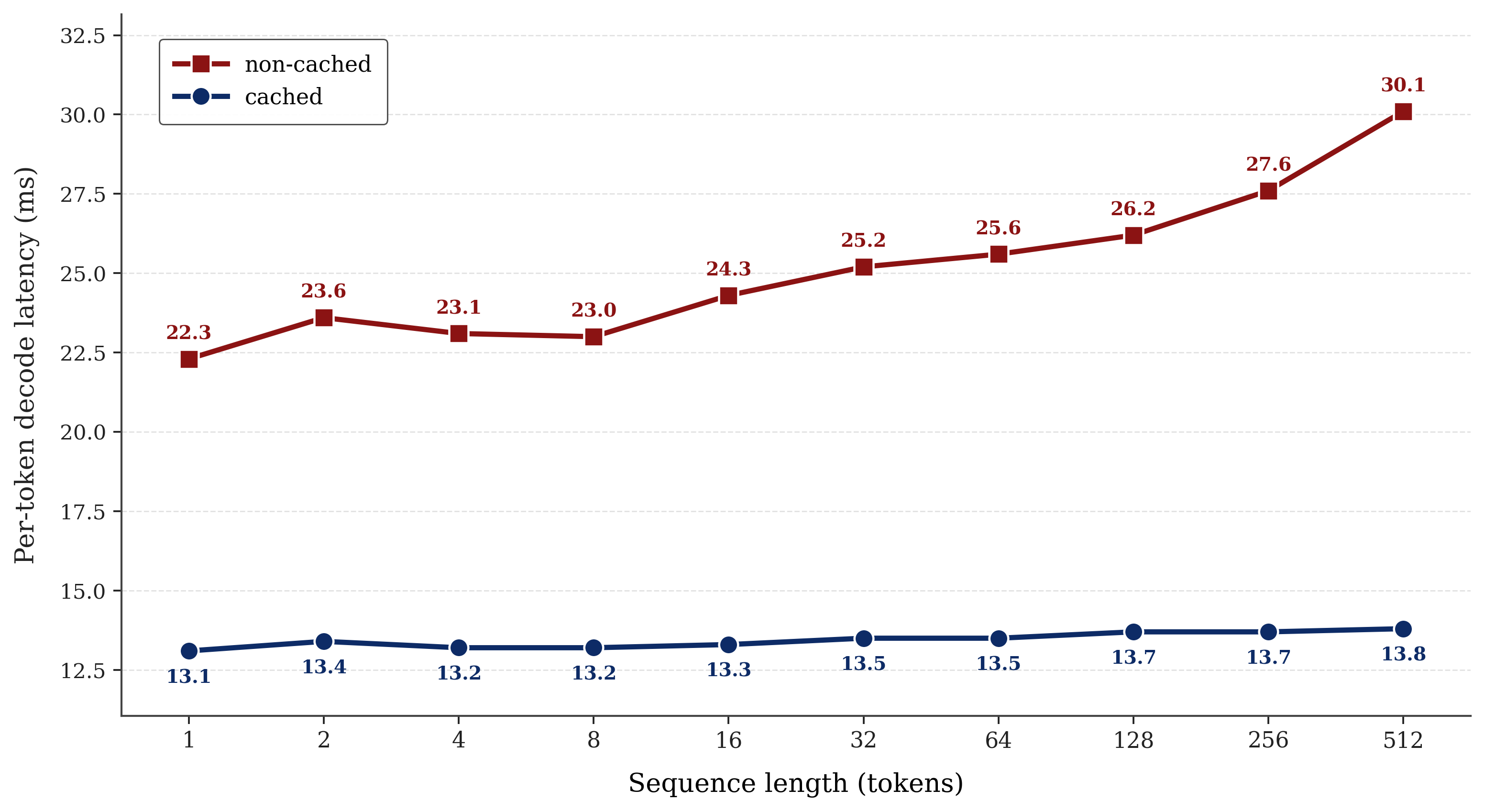}
    \caption{Per-token decode latency (ms) vs.\ sequence length (tokens) for cached (blue) and uncached (red) modes on a single H100 GPU. The encoder and decoder lengths are set to be equal.}
    \label{fig:latency_sweep}
\end{figure}

As shown in Table~\ref{tab:throughput}, decoder KV caching provides the primary efficiency gain. Enabling decoder caching alone (row~3) increases throughput from 2.19 to 3.26\,samples/s, achieving a $1.49\times$ speedup over the baseline. Supplementary encoder KV caching (row~4) further boosts throughput to 3.46\,samples/s ($1.58\times$ cumulative speedup), demonstrating that combining both caches yields the optimal configuration. Beyond caching, batched execution is critical for efficient GPU utilization. Without batching (row~5), throughput drops precipitously to 0.22\,samples/s, a $15.7\times$ slowdown compared to the fully cached, batched engine. KV cache reuse alone thus cannot guarantee high throughput unless the workload is parallelized across concurrent streams.

\begin{table}[t]
\centering
\small
\begin{tabular}{ccccc}
\toprule
\textbf{Enc} & \textbf{Dec} & \textbf{Batch} & \textbf{Tput\,(samples/s)\,$\uparrow$} & \textbf{Speedup} \\
\midrule
\ding{55} & \ding{55} & \ding{51} & 2.19 & 1.00$\times$ \\
\ding{51} & \ding{55} & \ding{51} & 2.37 & 1.08$\times$ \\
\ding{55} & \ding{51} & \ding{51} & 3.26 & 1.49$\times$ \\
\ding{51} & \ding{51} & \ding{51} & \textbf{3.46} & \textbf{1.58}$\times$ \\
\midrule
\ding{51} & \ding{51} & \ding{55} & 0.22 & 0.10$\times$ \\
\bottomrule
\end{tabular}
\caption{Inference throughput on a single H100 GPU (batch~16, 128 input tokens/sample, 3 runs with 1 warm-up). Speedup is relative to row~1 (batched, no cache).}
\label{tab:throughput}
\end{table}

Figure~\ref{fig:latency_sweep} further illustrates the effect of KV caching on incremental decoding latency. The caching approach maintains a nearly constant per-token latency of approximately 13--14\,ms regardless of cache length, whereas the uncached full forward pass increases from roughly 22\,ms to 30\,ms as the sequence grows. KV reuse thus removes the prefix re-encoding bottleneck and stabilizes decoding latency during long streaming sessions.

\subsection{Generalization and Evaluation on Real ASR Transcripts}
\label{subsec:generalization}

Table~\ref{tab:generalization} summarizes our generalization experiments across alternative model backbones, a hybrid streaming baseline, and English text normalization. We further evaluate robustness on real Vietnamese ASR transcripts. Protocol details for all four experiments are given in Appendix~\ref{subsec:extra_protocols}.

\begin{table}[t]
\centering
\footnotesize
\setlength{\tabcolsep}{3pt}
\begin{tabular}{cccccc}
\toprule
 & \multicolumn{2}{c}{\textbf{Backbone (Vi)}} & \multicolumn{2}{c}{\textbf{Hybrid (Vi)}$^{\dagger}$} & \textbf{En} \\
\cmidrule(lr){2-3} \cmidrule(lr){4-5} \cmidrule(lr){6-6}
\textbf{AL} & BARTpho & EnViT5 & PhoBERT & EnViT5 & T5 \\
 & & & + WFST & & \\
\midrule
3       & 8.44 & 6.00 & 11.09 & \textbf{5.48} & 10.68 \\
4       & 7.42 & 5.39 &  9.64 & \textbf{4.90} &  8.96 \\
5       & 7.24 & 5.20 &  9.24 & \textbf{4.74} &  8.14 \\
6       & 6.83 & 5.08 &  8.63 & \textbf{4.71} &  7.54 \\
7       & 6.75 & 4.98 &  8.54 & \textbf{4.63} &  7.23 \\
\midrule
Offline & 5.25 & 4.48 &  6.71 & \textbf{4.09} &  6.48 \\
\bottomrule
\end{tabular}
\caption{WER (\%) at discrete AL steps. All columns except PhoBERT + WFST are trained with our framework. Continuous AL values are rounded to the nearest chunk size of the hybrid baseline (e.g., $2.89 \rightarrow 3$). $^{\dagger}$Both systems are trained without ASR-error augmentation.}
\label{tab:generalization}
\end{table}

\paragraph{Backbone architectures.}
To verify that our gains are not tied to a single pretrained model, we retrain the full framework on BARTpho-syllable~\citep{tran22b_interspeech}, a denoising encoder-decoder with $132$M parameters ($2\times$ smaller than EnViT5) and a smaller pretraining corpus. As shown in Table~\ref{tab:generalization}, BARTpho yields higher absolute WER due to its reduced capacity, yet it follows the same latency-quality profile as EnViT5: WER decreases smoothly as AL grows and approaches its own offline counterpart (6.75\% at AL\,$=7$ vs.\ 5.25\% offline). This indicates that phrase-aligned mixup training, the latency penalty, and the weak-attention emission policy generalize across backbone architectures and pretraining objectives without modification.

\paragraph{Comparison with a hybrid streaming pipeline.}
We further compare against a hybrid tagger-transducer baseline that couples a PhoBERT~\citep{nguyen-tuan-nguyen-2020-phobert} span tagger with WFST verbalization rules~\citep{ho25_interspeech}. The hybrid system emits once per fixed-size chunk, so its latency is a chunk size in tokens rather than an AL. To place both systems on one axis, we round our model's continuous AL to the nearest chunk size (e.g., AL\,$=2.89$ to a chunk size of 3); the latency match is therefore approximate. Because deterministic WFST rules cannot reliably model the context-dependent and unpredictable nature of ASR recognition errors, we remove the training-time ASR-error augmentation for both systems in this comparison, which, as expected, slightly lowers the WER of our model (e.g., 6.00\% $\rightarrow$ 5.48\% at AL\,$=3$). As shown in Table~\ref{tab:generalization}, our model roughly halves the WER of the hybrid pipeline at every latency step (5.48\% vs.\ 11.09\% at AL\,$=3$; 4.63\% vs.\ 8.54\% at AL\,$=7$). Notably, our streaming model at AL\,$=3$ already outperforms the \emph{offline} hybrid system (6.71\%), suggesting that, on this benchmark, chunk-based tagging with handcrafted transducers does not match the generative capacity of an end-to-end seq2seq refiner.

\paragraph{Cross-lingual generalization.}
To assess cross-lingual transfer, we apply the same recipe to a pretrained T5 model~\citep{raffel2020exploring} on the English text normalization dataset of \citet{sproat17_interspeech}. As shown in Table~\ref{tab:generalization}, without any language-specific modification, the model exhibits the same behavior observed in Vietnamese: WER drops from 10.68\% at AL\,$=3$ to 7.23\% at AL\,$=7$, within $0.75$ points of the offline reference (6.48\%).

\paragraph{Real ASR transcripts.}
Finally, we evaluate refinement under realistic recognition noise on the multi-dialect ViMD corpus~\citep{dinh-etal-2024-multi}, using hypotheses produced by ChunkFormer-CTC~\citep{le2025chunkformer}. These transcripts contain diverse capitalization and punctuation omissions, CTC-induced errors, and loanword anomalies. With $\tau_{\text{emit}} = 0.02$, yielding an AL of $3.7$ on this dataset, our model reduces the WER of the raw ASR output from 22.37\% to 19.67\% (2.70 percentage points absolute, or 12.1\% relative), indicating that the refiner, trained only on rule-generated and synthetically corrupted text, remains beneficial on genuine ASR output. 

Representative qualitative failure cases across error categories are analyzed in Appendix~\ref{sec:error-analysis} (Table~\ref{tab:failed-cases}).

% \section{Conclusion}
% \label{sec:Conclusion}
% In this paper, we presented an end-to-end sequence-to-sequence framework for synchronous, real-time text stream refinement. By introducing adaptive phrase-aligned mixup training with stochastic cross-attention masking, a forced latency penalty loss, and a dynamic weak-attention emission policy, our model successfully eliminates misalignment hallucinations while enforcing monotonic generation. Empirical evaluations demonstrate that our approach maintains robust streaming performance across varying latency-accuracy trade-offs while achieving high inference throughput under optimized, fully cached, batch-optimized execution. Future work will explore scaling this framework to multi-lingual environments and integrating it into diverse live streaming applications. On Vietnamese, the model outperforms simultaneous generation baselines and a hybrid tagger-WFST pipeline across latency budgets, runs efficiently under fully cached, batched execution, and reduces the error rate of real ASR transcripts; a second backbone and an English benchmark show the same trend. Future work will extend the evaluation to more languages and recognizers and integrate the refiner into live streaming applications.

\section{Conclusion}
\label{sec:conclusion}
We present an end-to-end sequence-to-sequence framework for synchronous, real-time text stream refinement. By combining adaptive phrase-aligned mixup training with stochastic cross-attention masking, a forced latency penalty loss, and a dynamic weak-attention emission policy, our approach eliminates misalignment hallucinations while enforcing monotonic generation. Across Vietnamese benchmarks, our model outperforms simultaneous generation baselines and a hybrid tagger-WFST pipeline across all latency budgets, generalizes across backbone architectures and to English text normalization, reduces errors on real ASR transcripts, and achieves high throughput under fully cached, batched execution. Future work will extend evaluation to additional languages and recognizers and integrate the refiner into live streaming applications.

\section*{Limitations}

\paragraph{Synthetic Supervision and Real-World Noise.}
Our training pipeline relies on rule-based text normalization grammars and synthetic noise operators to construct phrase-level source-target alignments. While our evaluation on ViMD demonstrates positive transfer to real ASR transcripts, synthetic corruptions cannot capture the full spectrum of acoustic confusions, disfluencies, domain-specific out-of-vocabulary terms, and naturally occurring typographical or grammatical errors encountered in live speech recognition and incremental text input.

\paragraph{Monotonicity Assumption.}
Our dynamic weak-attention emission policy assumes a largely monotonic, left-to-right correspondence between source and target streams. While well suited for text refinement and inverse text normalization, this assumption may not generalize directly to sequence transduction tasks involving substantial long-range word reordering (e.g., simultaneous machine translation between syntactically divergent languages).

\paragraph{Text-Only Cascade and Model Footprint.}
Because the refiner operates on discrete ASR tokens without access to acoustic representations or lattice uncertainty, severe upstream recognition errors that alter phonetic plausibility cannot always be recovered from text alone. Additionally, our primary experiments evaluate a 275M-parameter encoder-decoder backbone on an H100 GPU. Further model compression or quantization will be required for deployment on resource-constrained edge devices.

\paragraph{Language Scope.}
Our primary evaluation focuses on Vietnamese (an isolating, tonal language with monosyllabic word structure and rich diacritical orthography), alongside a preliminary English transfer experiment (Section~\ref{subsec:generalization}). This focus is intentional: Vietnamese exhibits a particularly dense and challenging error profile for synchronous refinement, combining ASR-induced subword corruptions, diacritic drops, and semiotic normalization across a high-ambiguity tonal system, making it a strong stress test for our framework. While the core components (phrase-aligned masking, the latency penalty, and the weak-attention emission criterion) are architecture-agnostic and not tied to language-specific properties, validating the framework across additional typologically diverse languages (e.g., morphologically rich or character-segmented languages such as Arabic or Chinese) remains an important direction for future work.

% \section*{Acknowledgments}
% % TODO: Write acknowledgments

\bibliography{custom}

\appendix

\section{Appendix}
\label{sec:appendix}

\subsection{Error Typology}
\label{app:data_analysis}

\begin{table*}[!ht]
    \centering
    \small
    \renewcommand{\arraystretch}{1.5}
    \fontencoding{T5}\selectfont
    \begin{tabular}{@{}p{0.24\linewidth}p{0.35\linewidth}p{0.35\linewidth}@{}}
    \toprule
    \textbf{Error Category} & \textbf{Unrefined Source Stream (Input)} & \textbf{Refined Target (Output)} \\
    \midrule
    \textbf{ITN: Semiotic Spans} \newline (Spoken dates, times, and numbers) & hôm nay là ngày \textcolor{red}{hai mươi lăm tháng năm năm hai nghìn không trăm hai mươi sáu} & Hôm nay là ngày \textcolor{blue}{\textbf{25/05/2026}}. \\

    \textbf{ITN: Phonetic Spans} \newline (Spoken acronyms and URLs) & xem truyền hình trực tuyến trên \textcolor{red}{vê tê vê chấm vi en} & Xem truyền hình trực tuyến trên \textcolor{blue}{\textbf{vtv.vn}}. \\
    
    \textbf{Formatting Restoration} \newline (Capitalization and punctuation) & \textcolor{red}{c}hiều hôm qua chủ tịch tập đoàn \textcolor{red}{v}inamilk vừa phát biểu tại \textcolor{red}{h}à \textcolor{red}{n}ội & \textcolor{blue}{\textbf{C}}hiều hôm qua\textcolor{blue}{\textbf{,}} chủ tịch tập đoàn \textcolor{blue}{\textbf{V}}inamilk vừa phát biểu tại \textcolor{blue}{\textbf{H}}à \textcolor{blue}{\textbf{N}}ội\textcolor{blue}{\textbf{.}} \\
    
    \textbf{ASR Artifacts} \newline (CTC merges and misspellings) & chúng tôi sẽ \textcolor{red}{đitới} \textcolor{red}{hội nghịvào} \textcolor{red}{ngàymai} & Chúng tôi sẽ \textcolor{blue}{\textbf{đi tới}} \textcolor{blue}{\textbf{hội nghị vào}} \textcolor{blue}{\textbf{ngày mai}}. \\
    
    \textbf{Typographical Noise} \newline (Keyboard errors, omitted diacritics) & \textcolor{red}{cong ty dang phat trien phan mem moiw} & \textcolor{blue}{\textbf{Công ty đang phát triển phần mềm mới.}} \\
    
    \textbf{Regional Dialect Confusion} \newline (e.g., \emph{s/x}, \emph{ch/tr}, \emph{r/d}) & tôi đã \textcolor{red}{xắp sếp} xong tài liệu \textcolor{red}{dồi} & Tôi đã \textcolor{blue}{\textbf{sắp xếp}} xong tài liệu \textcolor{blue}{\textbf{rồi}}. \\
    
    \textbf{Compounding Corruptions} \newline (Multiple simultaneous errors) & \textcolor{red}{chieu} nay anh \textcolor{red}{se} họp \textcolor{red}{o toa} nhà \textcolor{red}{bitexco nha} & \textcolor{blue}{\textbf{Chiều}} nay anh \textcolor{blue}{\textbf{sẽ}} họp \textcolor{blue}{\textbf{ở tòa}} nhà \textcolor{blue}{\textbf{Bitexco nha.}} \\
    \bottomrule
    \end{tabular}
    \caption{Typology of streaming errors resolved by our model. The framework concurrently handles structural formatting loss, ASR boundary artifacts, complex phonetic and semiotic spans, and typographical noise within an incremental generation process. Target corrections and their corresponding source errors are highlighted for clarity.}
    \label{tab:error_typology}
\end{table*}

To qualitatively illustrate the compounding corruptions present in real-time text streams and the refinement capabilities of our proposed framework, we provide a detailed breakdown of the error taxonomy. As discussed in Section~\ref{sec:related_work}, traditional pipelines often address these corruptions in isolation, relying on cascaded modules for punctuation, spelling correction, and ITN.

In contrast, our generative model is trained via our stochastic online augmentation pipeline to resolve these errors simultaneously within a single forward pass. Table~\ref{tab:error_typology} summarizes the primary error categories our model addresses, accompanied by representative Vietnamese examples. We highlight the \textcolor{red}{specific stream corruptions} alongside their \textcolor{blue}{\textbf{refined corrections}} to illustrate the model's precise localization and structural rewrites.

\subsection{Details of Cached Batched Inference}
\label{subsec:padding_masks}
\paragraph{Encoder caching.} A naive incremental encoder reprocesses the full prefix $\mathbf{x}_{\le s}$ at every step, incurring $\mathcal{O}(s^2)$ self-attention cost for a prefix of length $s$. With a KV cache $\mathcal{C}^{\text{enc}}_s = \{(\mathbf{K}^{(l)}_{\le s},\, \mathbf{V}^{(l)}_{\le s})\}_{l=1}^{L_{\text{enc}}}$, the encoder processes only the new token $x_s$ at each step and retrieves past keys and values from the cache:
\begin{equation}
\mathbf{h}_s,\; \mathcal{C}^{\text{enc}}_s =
\text{Enc}\!\left(x_s,\; \mathcal{C}^{\text{enc}}_{s-1}\right),
\end{equation}
reducing the per-step encoder cost to $\mathcal{O}(s)$ and the total encoding cost over a source sequence of length $S$ from $\mathcal{O}(S^3)$ to $\mathcal{O}(S^2)$.

\paragraph{Decoder caching.} Let $\hat{\mathbf{y}}_{<i} = (y_1, \dots, y_{i-1})$ be the committed prefix at inner step $i$. Without caching, computing the next token requires a full forward pass over the prefix:
\begin{equation}
y_i,\; \mathbf{w}^{(s)} \;=\; \text{Dec}\!\left(\hat{\mathbf{y}}_{<i},\; \mathbf{h}_{\le s}\right),
\end{equation}
where $\mathbf{h}_{\le s}$ are the encoder hidden states up to the current step $s$, incurring a cost of $\mathcal{O}(i^2 + i \cdot s)$ per step. With per-sample decoder KV caches $\mathcal{C}^{\text{dec}}_{i} = \{(\mathbf{K}^{\text{sa},(l)}_{\le i-1},\, \mathbf{V}^{\text{sa},(l)}_{\le i-1},\, \mathbf{K}^{\text{ca},(l)}_{\le s},\, \mathbf{V}^{\text{ca},(l)}_{\le s})\}_{l=1}^{L_{\text{dec}}}$, only the single new token $y_{i-1}$ is forwarded per step:
\begin{equation}
y_i,\; \mathbf{w}^{(s)},\; \mathcal{C}^{\text{dec}}_{i}
\;=\; \text{Dec}\!\left(y_{i-1},\; \mathcal{C}^{\text{dec}}_{i-1},\; \mathcal{C}^{\text{enc}}_s\right),
\end{equation}
reducing the per-step cost to $\mathcal{O}(i + s)$, i.e., from quadratic to linear in prefix length. Here, $\mathbf{w}^{(s)}$ denotes the head-averaged cross-attention weights of the current decoder query at the chosen probe layer $l$, as defined in Equation~\ref{eq:emit_w_def}.
Because the encoder is causal, the hidden state $\mathbf{h}_j$ at position $j \le s$ depends only on $\mathbf{x}_{\le j}$ and is never revised when new tokens arrive. Consequently, the cross-attention keys and values projected from past encoder positions are permanent:
\begin{equation}
\begin{aligned}
\mathbf{K}^{\text{ca},(l)}_j &= W_{K}^{\text{ca},(l)}\, \mathbf{h}_j, \\
\mathbf{V}^{\text{ca},(l)}_j &= W_{V}^{\text{ca},(l)}\, \mathbf{h}_j,
\quad \forall\, j \le s,
\end{aligned}
\end{equation}
where $W_{K}^{\text{ca},(l)}$ and $W_{V}^{\text{ca},(l)}$ are the cross-attention key and value projection matrices of decoder layer $l$. Only the newly revealed $\mathbf{h}_{s}$ needs to be projected and appended to $\mathcal{C}^{\text{dec}}$ at each encoder step, making cross-attention cache refresh only $\mathcal{O}(1)$.

\paragraph{Padding masks for batched inference.} Since sequences in a batch have different lengths, KV caches are allocated to the maximum cache size in the batch, and positions beyond the true sequence length are masked out. For decoder self-attention at inner step $i$ (where cache slot $k$ stores the $k$-th decoder input $y_{k-1}$), the additive mask is
\begin{equation}
M^{\text{sa}}_{i,k} = \begin{cases} 0 & k \le i \\ -\infty & k > i \end{cases},
\end{equation}
preventing the query at position $i$ from attending to future or unwritten cache slots. For cross-attention, a complementary mask masks out encoder positions beyond the current read head $s$:
\begin{equation}
M^{\text{ca}}_{j} = \begin{cases} 0 & j \le s \\ -\infty & j > s \end{cases}.
\end{equation}
Since T5 uses relative position bias, it avoids the padding-shift issues associated with absolute positional encodings, as attention depends only on the relative offset between query and key positions.

\subsection{Dataset Construction and Alignment}
\label{subsec:dataset_details}
\paragraph{Deterministic components.}
Each example is stored as two parallel lists of phrases (a spoken-form source list and a written-form target list of equal length), together with one tag per position indicating whether it is a plain word, a semiotic span, or a phonetic span. Position $n$ of the source list corresponds to position $n$ of the target list. These lists are produced by the rule-based generation pipeline described in Section~\ref{subsec:dataset}: the written phrase is the original news text, and its spoken counterpart is the output of the normalization rules, so the phrase correspondence is a byproduct of generation and involves no statistical aligner or heuristic matching. Punctuation and casing removal is likewise deterministic. The token-level boundary $a(i)$ in Equation~\ref{eq:align_boundary} is then obtained by tokenizing the phrase lists and taking the last subword of the aligned source phrase.

\paragraph{Validity and coverage.}
Because alignments are recorded during generation, they are exact with respect to the rules: every target phrase is paired with the source phrase from which it was generated. This guarantee is relative to the rule set. A written phrase that the rules verbalize differently from how a speaker would say it yields a pair that is correctly aligned but not necessarily natural, and phenomena outside the rule set are not represented. We also conducted a separate human audit of selected generated pairs.

\paragraph{Synthetic components.}
All remaining corruptions are synthetic and are sampled online at training time with the probabilities in Table~\ref{tab:training_config}: character-level deletion, duplication, and diacritic removal, adjacent-word merging, whole-word substitutions from a correction-pair list, and confusion-pair substitutions (e.g., \texttt{ch}$\leftrightarrow$\texttt{tr}, \texttt{s}$\leftrightarrow$\texttt{x}, \texttt{d}$\leftrightarrow$\texttt{gi}). Word merging and character corruption are applied only to positions tagged as plain words. When two adjacent source words are merged, their target phrases are concatenated into a single aligned unit, preserving the phrase correspondence. Cross-attention masks are then constructed from the augmented phrase lists.

\subsection{Model Configuration}
\label{subsec:training_config}

\begin{table*}[t]
\centering
\footnotesize
\setlength{\tabcolsep}{2.5pt}
\setlength{\aboverulesep}{0pt}
\setlength{\belowrulesep}{0pt}
\renewcommand{\arraystretch}{1.15}
\begin{tabular}{lc|lc}
\toprule
\multicolumn{2}{c|}{\textbf{Backbone \& Tokenization}} & \multicolumn{2}{c}{\textbf{Optimization}} \\
\midrule
Backbone                  & \texttt{VietAI/envit5-base}     & Optimizer                        & AdamW ($\beta_1{=}0.9, \beta_2{=}0.999$) \\
Parameters                & 275M                            & Peak learning rate               & $1{\times}10^{-4}$ \\
Encoder / decoder layers  & 12 / 12                         & LR schedule                      & linear warm-up + cosine decay \\
Hidden / FFN size         & 768 / 3,072                      & Warm-up ratio                    & 5\% \\
Attention heads           & 12                              & Gradient clipping                & 5.0 \\
Tokenizer (vocabulary)    & SentencePiece (50{,}048)        & Weight decay / label smoothing   & 0.0 / 0.0 \\
Max source / target len.  & 256 / 256                       & Latency penalty weight $\lambda$ & 0.5 \\
\midrule
\multicolumn{2}{c|}{\textbf{Mixup \& Augmentation}} & \multicolumn{2}{c}{\textbf{Schedule \& Hardware}} \\
\midrule
Masking prob.\ $\rho$             & 0.3                  & Epochs                         & 20 \\
Lookahead margins $\mathcal{M}$   & $\{0,\dots,5\}$      & Per-device batch size          & 96 \\
Mask type                         & phrase-aligned       & Evaluation batch size          & 64 \\
Grammar augment / replace prob.   & 0.25 / 0.25          & Gradient accumulation steps    & 4 \\
Spelling augment / merge prob.    & 0.25 / 0.25          & Effective batch size           & 1{,}536 \\
Spelling corruption prob.         & 0.25                 & Hardware                       & $4\times$ NVIDIA H200 NVL \\
Character corruption rate         & 0.25                 & Precision                      & bfloat16 mixed \\
\bottomrule
\end{tabular}
\caption{Training configuration of our final model. Values correspond to Phase~2 of the training schedule described in Section~\ref{subsec:setup}.}
\label{tab:training_config}
\end{table*}

Table~\ref{tab:training_config} reports the full training configuration used for our final model on the 5M-pair refinement corpus.

\subsection{Baseline Implementation Details}
\label{subsec:baseline_impl}

All streaming baselines are trained on the same 5M-pair refinement corpus and evaluated with the same WER / I-WER / AL protocol described in Section~\ref{subsec:setup}.

\paragraph{Fair comparison setup.}
To isolate the contribution of each streaming policy from differences in capacity, vocabulary, or compute budget, we standardize every baseline to the same backbone configuration and optimization envelope as our method. Concretely, every baseline uses (i) the \texttt{VietAI/envit5-base} backbone or, when training from scratch is required by the official recipe, a Transformer matched to that configuration (12 encoder and 12 decoder layers, hidden dimension 768, FFN dimension 3072, 12 attention heads, shared source/target embeddings, 275M parameters); (ii) the same $50{,}048$ joint SentencePiece vocabulary as our final model; (iii) the same linear warm-up schedule of $5\%$ of total updates before the method-specific learning-rate decay; and (iv) the same effective batch size of $1{,}536$ samples on $4\times$ NVIDIA H200 NVL GPUs, trained for 20 epochs. Each baseline still uses its authors' official codebase for everything else, and the per-method paragraphs below only document what is genuinely method-specific: the training criterion, the wait/emit policy at inference, and, where applicable, the schedule used to expose the model to multiple latencies during training.

\paragraph{Multipath Wait-$k$~\citep{elbayad20_interspeech}.}
We fine-tune \texttt{envit5-base} with the multipath wait-$k$ recipe from fairseq\footnote{\url{https://github.com/facebookresearch/fairseq/tree/main/examples/simultaneous_translation}}. At each training step, the lag $k$ is sampled uniformly from $[1, |x|]$, without imposing any upper bound, and an upper-triangular cross-attention mask is constructed accordingly, so that a single model can be evaluated at any wait-$k$ at inference. All optimization hyperparameters match the offline T5 recipe in Section~\ref{subsec:setup}. Only the cross-attention mask differs.

\paragraph{AlignAtt~\citep{papi23_interspeech}.}
AlignAtt only modifies the inference-time read-write policy, not training. We therefore reuse the Multipath Wait-$k$ checkpoint above and replace the wait-$k$ schedule with the AlignAtt rule. At each decoding step, we read the cross-attention weights of the current decoder query and emit only if the most-attended source position lies at least $f$ tokens away from the streaming frontier. Otherwise, we issue a READ. The token threshold $f$ is swept to trace the WER-AL curve.

\paragraph{ITST~\citep{zhang-feng-2022-information}.}
We use the authors' official implementation\footnote{\url{https://github.com/ictnlp/ITST}} of the text-to-text recipe. Training optimizes a label-smoothed cross-entropy objective augmented with an information-transport regularizer, so that the generation loss and the read-write policy are learned jointly in a single end-to-end stage. We train with Adam ($\beta_1{=}0.9$, $\beta_2{=}0.98$), an inverse-square-root schedule, peak LR $5{\times}10^{-4}$, dropout $0.3$, and label smoothing $0.1$. At inference, the read-write decision is controlled by the information-transport threshold $\delta$, which we sweep to obtain the latency curve.

\paragraph{Wait-info~\citep{wait-info}.}
We use the authors' official implementation\footnote{\url{https://github.com/ictnlp/Wait-info}}. The wait-info training criterion samples $k$ uniformly per batch and additionally disables the wait-$k$ mask during the warm-up phase to stabilize the information-quantification head. We train with Adam, an inverse-square-root schedule, peak LR $3{\times}10^{-4}$, gradient clipping at $1.0$, dropout $0.3$, and label smoothing $0.1$. At inference, the information budget $K$ controls the latency.

\paragraph{MoE Wait-$k$~\citep{zhang-feng-2021-universal}.}
We use the authors' official MoE Wait-$k$ implementation\footnote{\url{https://github.com/ictnlp/MoE-Waitk}}. The expert lagging set is fixed to $\mathcal{K}=\{1, 3, 5, 7, 9, 11, 13, 15, 17, 19, 21, 23\}$ (one lag per attention head), and we keep the authors' default multipath sampler, which draws $k$ uniformly from $[1, |x|]$ at every step without imposing any upper bound. Training follows the recommended two-stage recipe: (i) an equal-weight pre-training stage in which all experts contribute uniformly, and (ii) a joint fine-tuning stage, warm-started from the stage-1 checkpoint, in which the expert parameters and the gating network are learned jointly. At inference, the test-time wait-$k$ value selects the corresponding expert (or a soft mixture) without retraining.

\subsection{Protocols for the Additional Experiments}
\label{subsec:extra_protocols}
This subsection details the protocols for the experiments in Section~\ref{subsec:generalization}. Unless stated otherwise, training follows the recipe of the main model (Table~\ref{tab:training_config}), WER is computed as in Section~\ref{subsec:setup}, and the streaming operating points are obtained by sweeping $\tau_{\text{emit}}$.

\paragraph{Latency definition.}
For our models, latency is Average Lagging in source tokens. The hybrid PhoBERT\,+\,WFST baseline~\citep{ho25_interspeech} processes the stream in fixed-size chunks, so its latency is the chunk size. In Table~\ref{tab:generalization}, each row pairs a chunk size of the hybrid system with the operating point of our model whose AL is closest to that integer value (e.g., $\text{AL}=2.89$ is reported in the row for 3), obtained via a finer-grained $\tau_{\text{emit}}$ search than the fixed grid in Table~\ref{tab:tau_emit_sweep} (which accounts for slight numerical differences between corresponding rows in Tables~\ref{tab:generalization} and~\ref{tab:tau_emit_sweep}). The two latency measures are thus comparable but not identical, and ``Offline'' denotes full-sentence decoding for both systems.

\paragraph{Second backbone.}
BARTpho-syllable~\citep{tran22b_interspeech} (132M parameters)\footnote{\url{https://huggingface.co/vinai/bartpho-syllable-base}} is trained with the same phrase-aligned mixup, latency penalty, and emission policy as EnviT5 on the same corpus.

\paragraph{Hybrid comparison.}
Because the deterministic WFST verbalizer of the hybrid baseline is not designed to recover ASR-style misspellings, both the hybrid system and our model are trained and evaluated without the ASR-error augmentation in this comparison. This explains why the EnviT5 numbers in the hybrid columns of Table~\ref{tab:generalization} differ from those in the backbone columns.

\paragraph{English.}
An English pretrained T5~\citep{raffel2020exploring}\footnote{\url{https://huggingface.co/google-t5/t5-base}} is trained with the same framework on the English text normalization data of \citet{sproat17_interspeech}. This benchmark covers normalization only and does not include the Vietnamese-specific augmentations.

\paragraph{Real ASR transcripts.}
We transcribe the ViMD corpus~\citep{dinh-etal-2024-multi} with ChunkFormer-CTC~\citep{le2025chunkformer} and feed the hypotheses to the main EnviT5 model without adaptation, using $\tau_{\text{emit}}=0.02$, which yields AL\,$=3.7$ on this dataset. Section~\ref{subsec:generalization} reports the WER of the raw hypotheses (22.37\%) and of the refined output (19.67\%).

\subsection{Comparison Results}
\label{subsec:detailed_results}

\begin{table*}[t]
\centering
\footnotesize
\setlength{\tabcolsep}{4pt}
\begin{tabular}{c *{6}{cc}}
\toprule
 & \multicolumn{2}{c}{\textbf{Ours}} & \multicolumn{2}{c}{AlignAtt} & \multicolumn{2}{c}{Multipath Wait-$k$} & \multicolumn{2}{c}{ITST} & \multicolumn{2}{c}{Wait-info} & \multicolumn{2}{c}{MoE Wait-$k$} \\
\cmidrule(lr){2-3}\cmidrule(lr){4-5}\cmidrule(lr){6-7}\cmidrule(lr){8-9}\cmidrule(lr){10-11}\cmidrule(lr){12-13}
\# & AL & WER & AL & WER & AL & WER & AL & WER & AL & WER & AL & WER \\
\midrule
1  & 1.36  & 11.07 & 2.93  & 14.58 & 1.44  & 40.33 & 2.49  & 45.16 & 2.05  & 39.80 & 1.37  & 36.65 \\
2  & 1.85  & 9.27  & 3.38  & 11.72 & 2.55  & 33.29 & 2.88  & 38.49 & 3.29  & 30.80 & 2.58  & 33.34 \\
3  & 2.26  & 7.90  & 3.96  & 9.25  & 3.55  & 28.49 & 3.15  & 34.37 & 4.20  & 23.51 & 3.76  & 30.01 \\
4  & 2.64  & 6.84  & 4.92  & 7.82  & 4.55  & 23.80 & 3.33  & 31.30 & 5.21  & 18.52 & 4.81  & 27.54 \\
5  & 2.82  & 6.44  & 5.53  & 7.38  & 5.55  & 20.21 & 3.45  & 28.46 & 6.23  & 15.13 & 5.84  & 25.18 \\
6  & 3.00  & 6.12  & 6.98  & 7.19  & 6.55  & 17.30 & 3.58  & 26.54 & 7.24  & 12.51 & 6.82  & 22.85 \\
7  & 3.19  & 5.84  & 7.66  & 7.10  & 7.54  & 15.07 & 3.66  & 24.76 & 8.26  & 10.70 & 7.84  & 21.04 \\
8  & 3.41  & 5.62  & 8.49  & 7.15  & 8.52  & 13.08 & 3.85  & 21.57 & 9.28  & 9.26  & 8.81  & 19.47 \\
9  & 3.67  & 5.46  & 9.47  & 7.22  & 9.50  & 11.69 & 4.05  & 19.81 & 10.31 & 8.48  & 9.73  & 17.69 \\
10 & 4.03  & 5.32  & 10.64 & 7.54  & 10.46 & 10.65 & 4.27  & 18.00 & 11.31 & 7.71  & 10.69 & 16.29 \\
11 & 4.57  & 5.20  & 12.06 & 8.01  & 11.41 & 9.76  & 4.63  & 16.73 & 12.29 & 7.04  & 11.61 & 15.03 \\
12 & 5.57  & 5.08  & 13.56 & 8.55  & 13.02 & 8.96  & 5.99  & 14.87 & 13.25 & 6.70  & 12.49 & 13.95 \\
13 & 6.73  & 5.01  & 15.56 & 9.01  & 15.12 & 8.03  & 7.41  & 13.60 & 15.65 & 5.83  & 13.89 & 12.75 \\
14 & 8.13  & 4.96  & --    & --    & --    & --    & 9.24  & 12.30 & --    & --    & 15.44 & 11.54 \\
15 & 9.24  & 4.92  & --    & --    & --    & --    & 11.37 & 11.06 & --    & --    & --    & --    \\
16 & 10.86 & 4.87  & --    & --    & --    & --    & 13.92 & 10.07 & --    & --    & --    & --    \\
17 & 13.51 & 4.79  & --    & --    & --    & --    & 15.92 & 9.03  & --    & --    & --    & --    \\
18 & 16.14 & 4.69  & --    & --    & --    & --    & --    & --    & --    & --    & --    & --    \\
\bottomrule
\end{tabular}
\caption{WER (\%) vs.\ Average Lagging (AL) for all methods. Each method column shows paired (AL, WER) data points sorted by AL ascending.}
\label{tab:wer_vs_al_full}
\end{table*}

Table~\ref{tab:wer_vs_al_full} provides the comprehensive numerical results corresponding to the latency-quality trade-off.

\paragraph{Degradation of Fixed-Schedule Policies.}
The numerical breakdown highlights the structural vulnerabilities of fixed-schedule approaches, specifically Multipath Wait-$k$ and MoE Wait-$k$. Although these models achieve reasonable accuracy at relaxed latency budgets, their error rates degrade catastrophically as the AL constraint tightens. For instance, at an aggressive AL of approximately 1.4 tokens, Multipath Wait-$k$ and MoE Wait-$k$ yield severe WERs of 40.33\% and 36.65\%, respectively. Because fixed-offset policies enforce a rigid emission schedule, they cannot accommodate the tokenization asymmetry inherent in refinement tasks. This forces the decoder to predict tokens before the full phonetic evidence has arrived, directly inducing hallucinations and severe misalignments in the low-AL regime.

\paragraph{Limitations of SiMT Baselines.}
Adaptive baselines derived from simultaneous machine translation (ITST, Wait-info, and AlignAtt) dynamically adjust their emission boundaries but still fall significantly short of our proposed method. These policies are explicitly optimized to detect cross-lingual reordering by anticipating future context. When applied to monotonic intralingual refinement, these anticipatory mechanisms result in overly conservative reading policies. For example, ITST restricts its operational range entirely, failing to drop below a 9.03\% WER even at its maximum AL of 15.92. While Wait-info eventually converges to a competitive WER of 5.83\%, it requires an impractical AL of 15.65 and suffers a massive degradation to a 39.80\% WER at a low AL of 2.05.

\paragraph{Robustness of the Dynamic Weak-Attention Emission Policy.}
In contrast, our proposed framework demonstrates superior robustness and dominates the baselines across all latency regimes. At moderate-to-high AL budgets, our model achieves a WER of 4.69\% at an AL of 16.14, nearly matching the offline upper bound of 4.48\%. More critically, in the low-AL regime required for live deployment, our model preserves highly competitive quality, maintaining a WER of 6.84\% even when pushed to an AL of 2.64. By triggering emission only when cross-attention to the newest frontier token decays, our policy naturally waits for complex multi-word source phrases to complete before emitting the target token. These results confirm that our combined training and inference mechanisms successfully teach the decoder to control adaptive latency safely without relying on external policy networks.

\subsection{Analysis of $\tau_{\text{emit}}$ in the Emission Policy}
\label{subsec:tau_emit_analysis}

\begin{table}[t]
\centering
\small
\begin{tabular}{ccc}
\toprule
$\tau_{\text{emit}}$ & AL ($\downarrow$) & WER ($\downarrow$) \\
\midrule
0.002 & 13.51 &  4.79 \\
0.003 & 10.86 &  4.87 \\
0.004 &  9.24 &  4.92 \\
0.005 &  8.13 &  4.96 \\
0.007 &  6.73 &  5.01 \\
0.010 &  5.57 &  5.08 \\
0.015 &  4.57 &  5.20 \\
0.020 &  4.03 &  5.32 \\
0.025 &  3.67 &  5.46 \\
0.030 &  3.41 &  5.62 \\
0.035 &  3.19 &  5.84 \\
0.040 &  3.00 &  6.12 \\
0.045 &  2.82 &  6.44 \\
0.050 &  2.64 &  6.84 \\
0.060 &  2.26 &  7.90 \\
0.070 &  1.85 &  9.27 \\
0.080 &  1.36 & 11.07 \\
0.090 &  0.80 & 13.26 \\
0.100 &  0.19 & 15.97 \\
\bottomrule
\end{tabular}
\caption{Sweep of the emission threshold $\tau_{\text{emit}}$ on the held-out test set, with the cross-attention probe layer fixed to $l{=}12$. AL is reported in source tokens, and WER is the overall word error rate ($\downarrow$).}
\label{tab:tau_emit_sweep}
\end{table}

\begin{table*}[!ht]
\centering
\small
\setlength{\tabcolsep}{3pt}
\renewcommand{\arraystretch}{1.5}
\fontencoding{T5}\selectfont
\begin{tabular}{@{}p{0.15\linewidth} p{0.41\linewidth} p{0.41\linewidth}@{}}
\toprule
\textbf{Category} & \textbf{Reference Target} & \textbf{Model Prediction} \\
\midrule

\multirow{2}{*}{\textbf{Punctuation}}
& Hàng ngày\textcolor{blue}{\textbf{[,]}} bà Thanh không giao tiếp với ai xung quanh mà sống khép kín.
& Hàng ngày\textcolor{red}{[]} bà Thanh không giao tiếp với ai xung quanh mà sống khép kín. \\[3pt]

& Bị mụn nhọt\textcolor{blue}{\textbf{[,]}} suýt mất chân vì đắp lá và gan cóc.
& Bị mụn nhọt\textcolor{red}{[]} suýt mất chân vì đắp lá và gan cóc. \\
\midrule

\multirow{2}{*}{\textbf{Capitalization}}
& Biểu tình rầm rộ tại Bulgaria đòi \textcolor{blue}{\textbf{Thủ}} tướng từ chức.
& Biểu tình rầm rộ tại Bulgaria đòi \textcolor{red}{thủ} tướng từ chức. \\[3pt]

& Trường \textcolor{blue}{\textbf{Đại}} học Thông tin liên lạc 118 học viên sĩ quan tốt nghiệp.
& Trường \textcolor{red}{đại} học Thông tin liên lạc 118 học viên sĩ quan tốt nghiệp. \\
\midrule

\multirow{2}{*}{\textbf{Numeric value}}
& Không quốc gia Đông Nam Á nào sở hữu loại trực thăng lại có cơ cấu \textcolor{blue}{\textbf{045}} cánh quạt đồng trục như vậy.
& Không quốc gia Đông Nam Á nào sở hữu loại trực thăng lại có cơ cấu \textcolor{red}{không 45} cánh quạt đồng trục như vậy. \\[3pt]

& Cho vay thì rất nhiều lần không nhớ hết, nhưng gom lại \textcolor{blue}{\textbf{04}} giấy nợ thành 73,19 lượng vàng.
& Cho vay thì rất nhiều lần không nhớ hết nhưng gom lại \textcolor{red}{không 4} giấy nợ thành 73,19 lượng vàng. \\
\midrule

\multirow{2}{*}{\textbf{Numeric format}}
& Bộ phim dài 180 tập và chính thức phát sóng tại Việt Nam vào đầu \textcolor{blue}{\textbf{2:24:14}}.
& Bộ phim dài 180 tập và chính thức phát sóng tại Việt Nam vào đầu \textcolor{red}{2h24 14}. \\[3pt]

& Ánh được giải cứu \textcolor{blue}{\textbf{một giờ}} sau đó nhờ sự tinh nhạy của các công an địa phương nhanh tay đoạt con dao trong tay bà Thảo.
& Ánh được giải cứu \textcolor{red}{1h} sau đó nhờ sự tinh nhạy của các công an địa phương nhanh tay đoạt con dao trong tay bà Thảo. \\
\midrule

\multirow{2}{=}{\textbf{Acronyms \& Foreign Names}}
& Có lẽ đó là hai ngày quay khổ sở nhất trong sự nghiệp của tôi \textcolor{blue}{\textbf{Ian Beattie}} chia sẻ.
& Có lẽ đó là hai ngày quay khổ sở nhất trong sự nghiệp của tôi, \textcolor{red}{Yan Biti} chia sẻ. \\[3pt]

& Tình báo Trung Quốc đã đặt hàng \textcolor{blue}{\textbf{Gennady rhinos}}, công dân Nga gốc Ukraine đánh cắp thông tin mật về \textcolor{blue}{\textbf{NITKA}} dưới dạng tài liệu, hình vẽ, ảnh số ghi trong đĩa USB với giá 880 vòng USD.
& Tình báo Trung Quốc đã đặt hàng \textcolor{red}{Gennady renault} công dân Nga gốc Ukraine đánh cắp thông tin mật về \textcolor{red}{NISCA} dưới dạng tài liệu hình vẽ, ảnh số ghi trong đĩa USB với giá 880 vòng USD. \\
\midrule

\multirow{2}{*}{\textbf{Diacritic}}
& Chúng tôi sẽ cùng nhau nỗ lực để vượt qua những gì đang \textcolor{blue}{\textbf{xảy}} ra.
& Chúng tôi sẽ cùng nhau nỗ lực để vượt qua những gì đang \textcolor{red}{xẩy} ra. \\[3pt]

& Ngoài ra, quá trình lão hóa diễn ra nhanh là do ảnh hưởng bởi tác động thời gian, môi trường và chế độ dinh dưỡng, sự thiếu hụt collagen sẽ gây ra tình \textcolor{blue}{\textbf{trạng}} da khô sần, chảy xệ, thiếu tính đàn hồi và xuất hiện ngày càng nhiều nếp nhăn.
& Ngoài ra, quá trình lão hóa diễn ra nhanh là do ảnh hưởng bởi tác động thời gian, môi trường và chế độ dinh dưỡng, sự thiếu hụt collagen sẽ gây ra tình \textcolor{red}{trang} da khô sần, chảy xệ, thiếu tính đàn hồi và xuất hiện ngày càng nhiều nếp nhăn. \\
\bottomrule
\end{tabular}
\caption{Representative failure cases (two per category) at $\tau_{\text{emit}} = 0.02$. \textcolor{blue}{\textbf{Blue bold}} marks the reference span, whereas \textcolor{red}{red} marks the predicted span.}
\label{tab:failed-cases}
\end{table*}

Our dynamic emission policy (Section~\ref{subsec:emission_policy}) READs an additional source token whenever the cross-attention probe at decoder layer $l$ assigns mass of at least $\tau_{\text{emit}}$ to the most recently arrived source tokens, and WRITEs otherwise. The threshold $\tau_{\text{emit}}$ is therefore the only inference-time knob that trades quality for latency: a small $\tau_{\text{emit}}$ makes the model wait until it is highly confident that no additional source context is required (high AL, low WER), whereas a large $\tau_{\text{emit}}$ tolerates a noisier frontier and emits earlier (low AL, higher WER).

Table~\ref{tab:tau_emit_sweep} reports the full sweep on the held-out test set with the probe layer fixed to $l{=}12$ (top of the decoder). The mapping $\tau_{\text{emit}} \mapsto (\text{AL}, \text{WER})$ is smooth and monotone: AL decreases monotonically from $13.51$ down to $0.19$ tokens as $\tau_{\text{emit}}$ grows from $0.002$ to $0.100$, while WER increases monotonically from $4.79\%$ to $15.97\%$. This confirms that a \emph{single} trained checkpoint can be deployed across the entire AL operating range simply by tuning $\tau_{\text{emit}}$, with no retraining required.

The curve exhibits a clear knee around $\tau_{\text{emit}}\in[0.015, 0.030]$, where AL drops from roughly $4.6$ to $3.4$ tokens at a cost of only $0.42$ WER points. For deployments targeting a tight latency budget ($\text{AL} \approx 2$ to $3$ tokens), $\tau_{\text{emit}} \in [0.04, 0.06]$ is recommended. For quality-sensitive settings with a relaxed budget ($\text{AL} \geq 5$), values in $[0.005, 0.010]$ recover most of the offline accuracy. Beyond $\tau_{\text{emit}}\approx 0.06$, WER degrades superlinearly because the policy begins emitting before the streaming frontier has delivered sufficient evidence. At the most aggressive setting ($\tau_{\text{emit}}{=}0.100$, $\text{AL} \approx 0.2$), WER more than triples relative to the high-AL anchor, reflecting catastrophic misnormalization of semiotic phrases when the model is forced to commit before any frontier evidence has arrived. These results justify treating $\tau_{\text{emit}}$ as a deployment-time latency dial rather than a hyperparameter that must be co-tuned during training.

\subsection{Qualitative Error Analysis}
\label{sec:error-analysis}

Table~\ref{tab:failed-cases} presents two representative failure cases per error category on the held-out Vietnamese benchmark at $\tau_{\text{emit}} = 0.02$.

The examples reveal clear, category-specific patterns. \textbf{Punctuation} failures primarily involve omitted clause-boundary commas after short introductory phrases (e.g., \vi{\textit{Hàng ngày}}), where prosodic pauses are optional in Vietnamese prose and lack strong lexical cues under limited lookahead. \textbf{Capitalization} errors reflect under-capitalization of official titles (e.g., \vi{\textit{Thủ tướng}}, ``Prime Minister'') and institutional designations (e.g., \vi{\textit{Đại học}}, ``University''), where Vietnamese journalistic conventions vary across outlets. \textbf{Numeric value} errors occur when the model segments a leading zero as the standalone word \vi{\textit{không}} (``zero/none''), splitting \texttt{045} into \vi{\texttt{không~45}}. This stems from leading-zero segmentation ambiguity when cardinal counts are preceded by spoken \vi{\textit{không}}. \textbf{Numeric format} disagreements (e.g., \texttt{2:24:14} vs.\ \texttt{2h24~14}, or \vi{\texttt{một giờ}} vs.\ \texttt{1h}) largely reflect stylistic variation between formal and abbreviated timestamp conventions rather than semantic misnormalization. \textbf{Acronym and foreign-name} errors arise when the model must reconstruct unseen loanwords or spelled-out acronyms from phonetic approximations (e.g., \textit{Ian Beattie} $\rightarrow$ \textit{Yan Biti} and \textit{NITKA} $\rightarrow$ \textit{NISCA}), where local context cannot uniquely disambiguate out-of-vocabulary orthography. Finally, \textbf{diacritic} failures consist of isolated vowel-diacritic or tone-mark substitutions between valid Vietnamese syllables (e.g., \vi{\textit{xảy}}~$\to$~\vi{\textit{xẩy}}, \vi{\textit{trạng}}~$\to$~\vi{\textit{trang}}) when local context leaves both forms plausible.

\end{document}